# Mathematical AI-Feedback Map: Making Expert Diagnostic Reasoning Visible in Engineering Mathematics Assessment

Lili Chen[1,2], Winn Wing-Yiu Chow[1], Andrew Chester[1], Sachitha Bandara[1], and Stella Peng[1]
*The University of Melbourne[1] and Monash University[2]*
*Corresponding Author Email: lili.chen@monash.edu*

## ABSTRACT

### CONTEXT

In engineering mathematics, where errors are frequently logical rather than computational, conventional text-based marker comments and model solutions struggle to localise the precise point at which a student’s reasoning departs from the correct path. Generative AI has made personalised feedback scalable, but current AI feedback remains overwhelmingly text-centric and prone to inaccuracy. Two dimensions remain comparatively unexplored: the spatial or visual representation of diagnostic feedback, and its influence on whether students attribute lost marks to the external marker or to their own correctable reasoning.

### PURPOSE OR GOAL

This study introduces *Mathematical AI-Feedback Maps*, instructor-architected diagnostic flowcharts in which the points of logical divergence are pre-defined by the instructor and rendered for individual students through a human-in-the-loop (HITL) AI pipeline. We investigate whether supplementing traditional text feedback with these visual logic-traces improves students’ error localisation and reduces extraneous cognitive load, yields incremental gains in perceived clarity and actionability, and shifts students’ causal attribution toward internal, controllable logical failure.

### APPROACH OR METHODOLOGY/METHODS

We employed a qualitative design in a final-year undergraduate electrical engineering subject, focusing on a single high-error question. Six semi-structured interviews were conducted and analysed using reflexive thematic analysis to understand students’ cognitive and pedagogical interactions with the feedback maps.

### ACTUAL OR ANTICIPATED OUTCOMES

During interviews, students indicated strong agreement that the visual roadmap revealed logical errors missed in text feedback and improved error localisation, though they were divided on whether it should completely replace written feedback.

### CONCLUSIONS/RECOMMENDATIONS/SUMMARY

Findings are indicative rather than definitive given the small sample, but they consistently support a HITL model in which instructor-architected visual feedback supplements, rather than replaces, traditional text feedback. The Feedback map shows particular promise for improving error localisation and enhancing actionability regarding their mathematical reasoning, and the study yields concrete design principles for scaling expert diagnostic feedback in engineering mathematics.

# Introduction

Feedback is among the most powerful influences on student achievement, yet its quality and timeliness are difficult to sustain in the large-enrolment courses that characterise undergraduate engineering (Hattie & Timperley, 2007). Under marking pressure, instructors frequently resort to abbreviated marginalia that assume a level of schema the student has not yet developed, a phenomenon of expert blindness in which the marker’s reasoning remains implicit. This problem is acute in engineering mathematics, where the predominant failure mode is logical rather than arithmetic: a multi-step derivation may break down at a single point of reasoning that dense, linear text struggles to localise. A model solution shows the student the correct path, but rarely the specific point at which their own logic diverged from it (Söderström & Palm, 2024; Sweller, 1988). Generative AI (GenAI) has made personalised feedback scalable, but current AI feedback is overwhelmingly text-centric and prone to inaccuracy when unconstrained (Reddig et al., 2025) and grounding it in instructor-defined expertise through a Human-In-The-Loop (HITL) approach improves its quality (Cohn et al., 2026). Two further gaps remain unaddressed: mathematics feedback rarely employs visual or spatial formats to make reasoning and logic explicit, and little is known about whether visual feedback shifts students’ attribution for lost marks from the external marker to their own correctable reasoning (Weiner, 2010).

This study introduces *Mathematical AI-Feedback Maps*: diagnostic flowcharts in which an instructor authors a *Master Logic Path* (MLP) from the model solution and pre-defines common *Divergence Points* where student reasoning historically departs from it. A HITL AI pipeline then maps each student’s work and the instructor’s feedback onto this structure, rendering the student’s error as a distinct branch, so that instructor expertise is scaled rather than replaced. Comparing traditional text feedback with the Feedback Map for the same piece of work, the study addresses three research questions: **RQ1 (Diagnostic Efficiency)**: How does the transition from text-based criteria to an instructor-architected Feedback Map influence students’ perceived cognitive load and their ability to successfully localise errors? **RQ2 (The Metacognitive Delta)**: In what ways do spatial logic-traces enhance a student’s perceived clarity and actionability regarding their mathematical reasoning? **RQ3 (Causal Attribution)**: How does the visualisation of expert-defined logic nodes influence a student’s internal causal attribution during the self-reflection phase of the Self-Regulated Learning (SRL) cycle?

# Literature Review

## Visual Feedback and the Representational Gap in Mathematics

Feedback effects are notably inconsistent in mathematics, and a recent systematic review found that research has clustered around feedback *content* and *timing* while other characteristics remain neglected (Söderström & Palm, 2024). Most of this feedback is verbal or symbolic text, and whether a *spatial* or *diagrammatic* representation might be processed more effectively remains largely unaddressed.

Cognitive Load Theory holds that dense linear text imposes high extraneous load in multi-step problem domains, because the learner must reconstruct the underlying logical structure while simultaneously decoding the prose (Sweller, 1988). Graphic organisers and diagrams are theorised to mitigate this by externalising structural relationships — sequence, dependency, and causation — into a form that offloads working memory. Ainsworth’s (2006) DeFT framework further argues that pairing a symbolic representation with a complementary visual one can constrain misinterpretation and construct deeper understanding, especially for students in a second language. Together, these theories predict that a visual logic-trace should pinpoint a student’s point of departure more efficiently than equivalent marginalia. Path-sensitive feedback has a strong precedent in example-tracing tutors, which compare each student step against an instructor-authored behaviour graph of correct and anticipated incorrect paths, and return hints and error messages specific to the path the student has taken (Aleven et al., 2009). However, these tutors require students to work step by step within a structured interface, and the behaviour graph remains internal to the system rather than being shown to the learner. Visualising such a logic-trace as feedback on free-form mathematical work has rarely been tested.

## Generative AI in Assessment

The recent emergence of GenAI has made personalised feedback scalable, but has not closed this gap. Current AI-feedback research remains overwhelmingly text-centric, and inappropriate criteria and questions could have a significant impact on AI accuracy and reliability (Chen et al., 2025). Such findings reinforce the importance of grounding AI-generated feedback in instructor-defined expertise rather than relying on unconstrained generation. Pecuchova et al. (2026) reported that students perceived GenAI feedback as beneficial and often comparable to instructor feedback, yet instructor feedback produced stronger performance gains on complex modelling tasks, and GenAI feedback was found to be linguistically more repetitive. Addressing this quality gap, Cohn et al. (2026) introduced CoTAL, a human-in-the-loop chain-of-thought prompting approach that iteratively incorporates instructor and student feedback to refine GenAI grading. Their evaluation demonstrated gains of up to 38.9% in GPT-4’s scoring accuracy. However, the CoTAL evaluations were conducted within K-12 STEM curricula, and similar HITL feedback approaches have rarely been examined in higher education, particularly in engineering mathematics, where the diagnostic challenge is not classifying short answers against a rubric but localising the precise logical step at which a multi-step derivation breaks down.

## Self-Regulated Learning

This study draws on Zimmerman’s social-cognitive model of Self-Regulated Learning, which conceptualises learning as a cyclical process comprising three phases: forethought, performance, and self-reflection (Zimmerman, 2002; Zimmerman & Moylan, 2009). The self-reflection phase, which is activated when students receive feedback on a completed task, is where the pedagogical impact of feedback design is most directly realised. Within this phase, learners engage in two interrelated sub-processes: self-judgment, which integrates self-evaluation against a standard with causal attribution for the observed outcome, and self-reaction, which determines whether the learner responds adaptively or defensively to that judgment.

The nature of the causal attribution that students form during self-judgment is consequential. Weiner’s (1985, 2010) attribution theory is classified along three dimensions — locus, stability, and controllability. A substantial body of evidence demonstrates that internal, unstable, and controllable attributions (e.g., “I misapplied a specific step”) sustain motivation and adaptive future strategy, whereas external or stable attributions (e.g., “the marking was too harsh”) produce helplessness and disengagement. In engineering mathematics, where students frequently externalise responsibility for lost marks onto the marker or the rubric, scaffolding a shift toward internal causal attribution is therefore a high-leverage pedagogical outcome.

# Methodology

This study employs a qualitative design to explore student engagement and cognitive responses to the feedback map (Creswell & Creswell, 2023). The assignment was graded and all 160 students have received text-based feedback from markers. They were invited to opt in to the Feedback Map program; 24 did so and each received a personalised Feedback Map. All 24 were then invited to a follow-up interview, and six volunteered (response rate 25%). No further selection criteria were applied, participation was voluntary at both stages, and interview data were anonymised before analysis. The study comprised four phases, of which Phases 1 and 2 implement the Feedback Map’s three components: human-defined logic, AI processing, and visual divergence.

## Phase 1: Instructor Architecture (The “Human-in-the-Loop” Pipeline)

The question selected was from a final-year undergraduate subject in Electrical Engineering covering linear time-invariant systems. The selected question required students to demonstrate that a first-order differential equation system is time-invariant, in which approximately 30% of the cohort produced an error. Unlike purely computational tasks, this question demanded a structured chain of logical reasoning. It is well suited to testing whether visual feedback localises a student’s point of departure more precisely than text. The instructor constructed a Master Logic Path encoding the ideal solution as discrete, assessable logic nodes, from definition recall through time-shift application, signal substitution, and chain-rule execution to the conclusion. *Divergence Nodes*, junctures where reasoning historically departed from the expert path, were then defined. For each divergence node, the instructor authored a targeted diagnostic hint. This ensured the feedback was anchored in domain expertise rather than generic AI-generated commentary, preserving the pedagogical intentionality of the feedback design.

### Phase 2: AI Processing and Visual Divergence (The Technical Engine)

Figure 1 shows the process pipeline of feedback map generation. Each submission was transformed into personalised visual feedback through three operations: (1) OCR-to-LaTeX translation rendered the handwritten notation as machine-readable LaTeX; (2) node alignment, performed by SparkAI, a university-provided tool powered by Claude Sonnet 4.6, compared the student’s steps against the logic path of the model solution to identify the first point of logical departure; and (3) visual generation produced a personalised Mermaid script, a text-based diagramming syntax suited to multi-step proofs, which rendered a feedback map that distinguished the student’s path from the expert path. SparkAI was prompted with three inputs: the master flowchart in Mermaid syntax, the student’s LaTeX answer, and the demonstrator’s error statement, which is instructed to highlight the error using visual markers and inline comments.

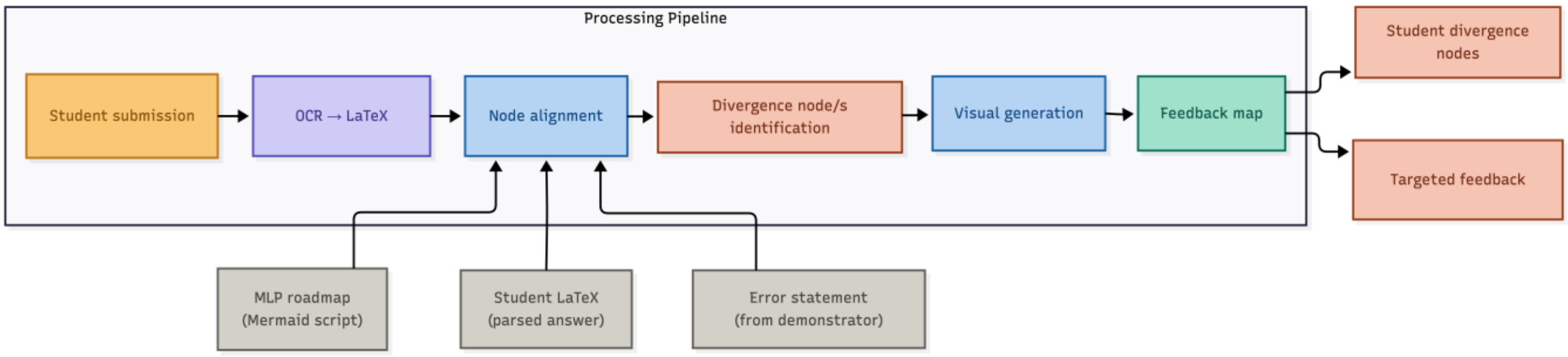

**Figure 1: Processing Pipeline of Feedback Map Generation**

### Phase 3: Sequential Feedback Exposure

The intervention is delivered in two distinct stages to measure the effect on metacognition.

- **Stage A (Baseline — Week 1):** In the first week following the return of marked scripts, students receive their question attempt accompanied by traditional text-based marker comments and a model solution.
- **Stage B (Intervention — Week 2):** One week later, the AI-generated Feedback map is released (see Figure 2a and 2b as an example). Students interact with the visual divergence points that map their own attempt against the expert solution path. This one-week interval is critical: it ensures that Stage B provides the visual format for review, rather than the effect of simply reviewing the solution a second time simultaneously.

### Phase 4: Qualitative Semi-Structured Interviews

To gain deeper insight into the cognitive impact of the intervention, follow-up semi-structured interviews lasting approximately 15 to 20 minutes ($n=6$) were conducted. To mitigate recollection bias, this layered walkthrough began with a recall task, requiring students to reconstruct their error narrative based solely on their memory of the traditional text feedback and model solution. Next, during the visual confrontation stage, the personalised Mathematical AI-Feedback Map was displayed on-screen, and students narrated their cognitive process upon seeing their specific point of divergence. Students evaluated the unique benefits and specific visual features of the map compared to standard written feedback before assessing their confidence in fixing the logical error in a hypothetical new problem. The interview protocol was structured to explore these core themes through a series of targeted questions:

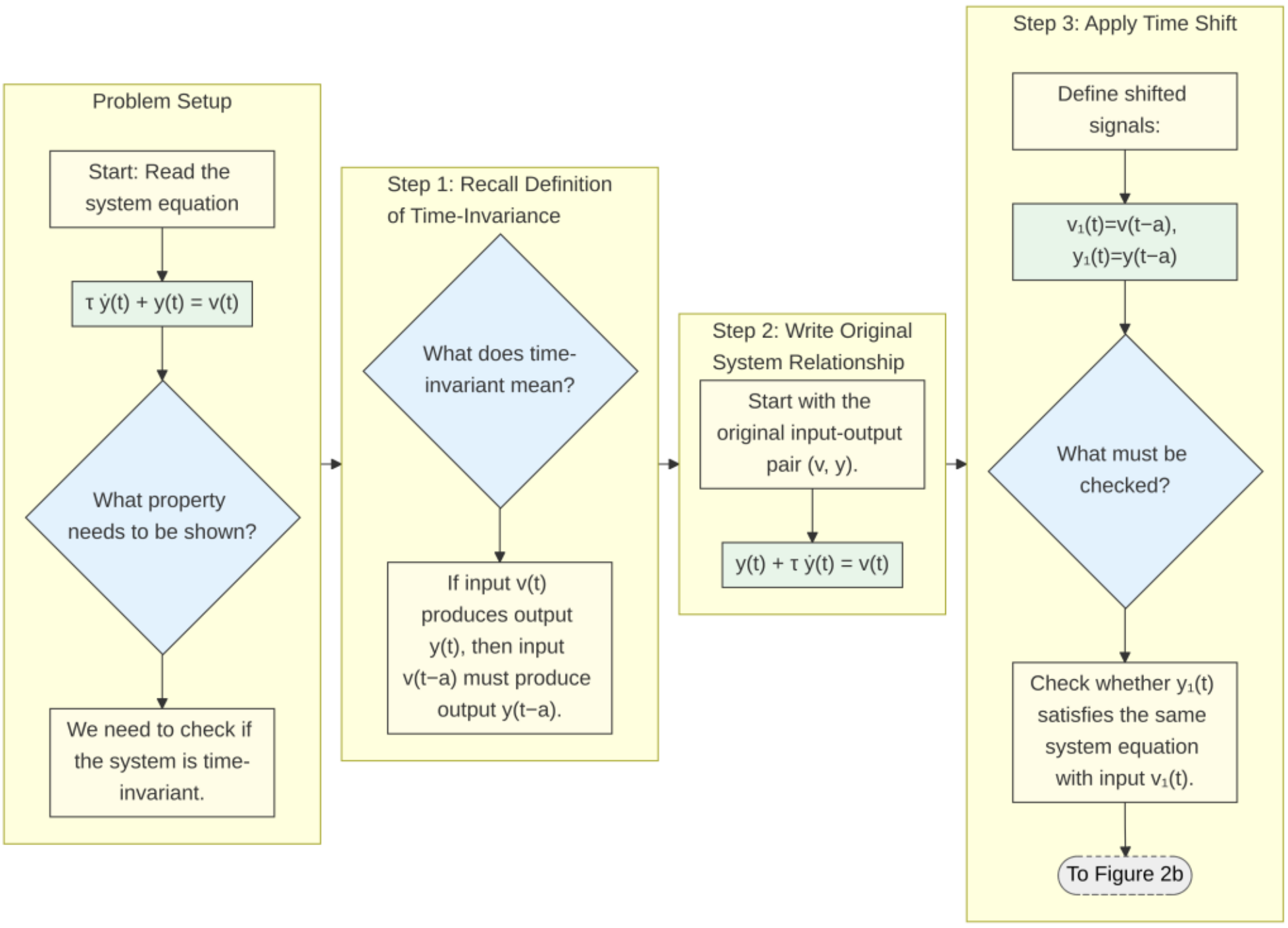

**Figure 2a: Visual Mathematical AI-Feedback Map for Students (Part I)**

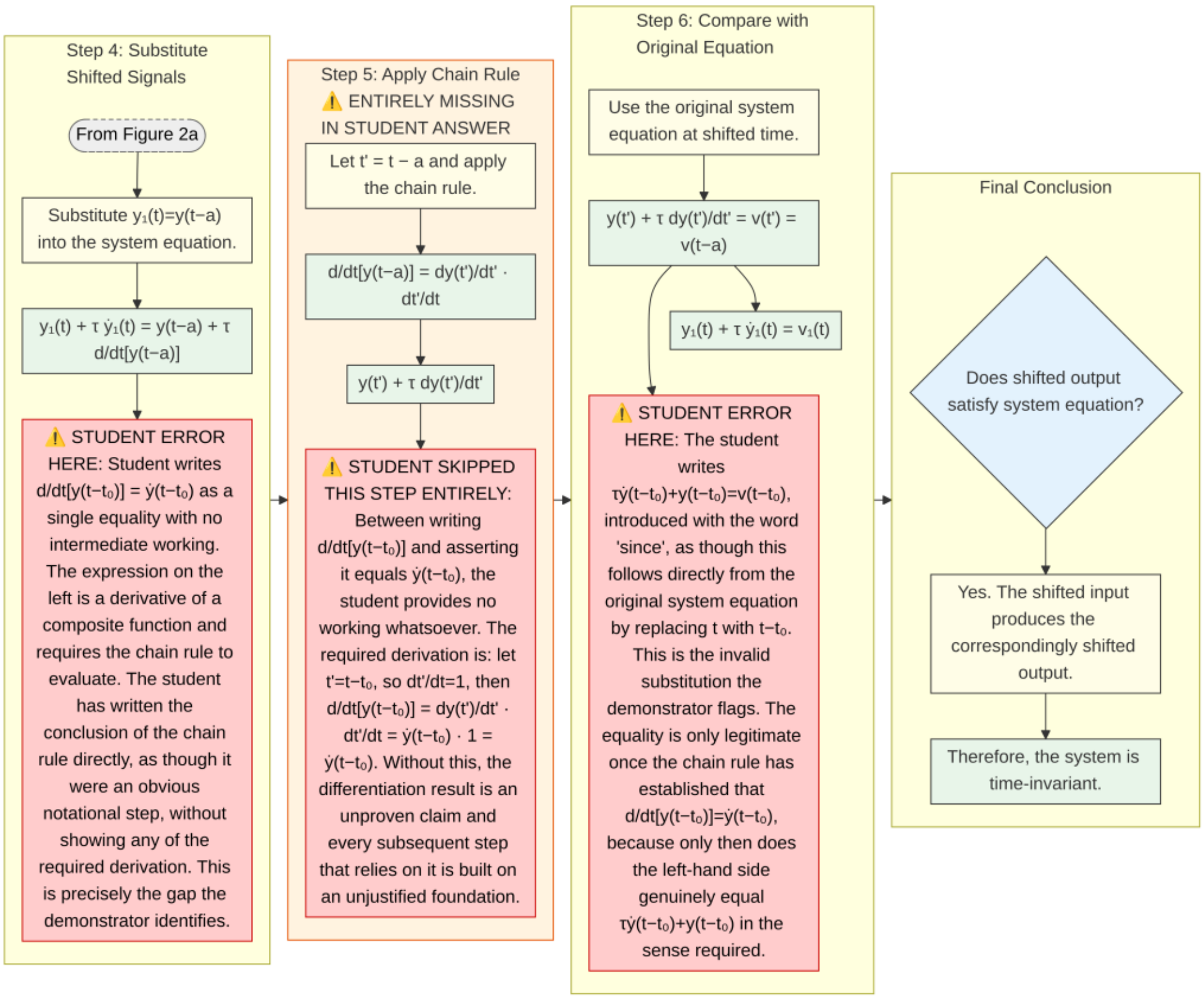

**Figure 2b: Visual Mathematical AI-Feedback Map for Students (Part II)**

- **Error Localisation:** To understand visual identification, students were asked, “*Looking at your Feedback Map, can you show me where your first mistake is?*” and “*Which part of the map made this easy or difficult to work out?*”

- **Pedagogical Comparison:** To evaluate the tool against traditional feedback, the protocol asked, “*Compared with the model solution, does the map make the correct mathematical reasoning easier to understand? Why or why not?*” and “*What is the unique benefit of the Feedback Map when you already have the standard feedback and model solution?*”
- **Clarity and Actionability:** To measure self-regulatory impact, students were asked, “*After looking at the Feedback Map, do you have a clearer understanding of why you lost marks?*” and “*How clear are you now about how you could improve in future assessments?*”
- **Design Feedback and Future Use:** To gather constructive feedback for future iterations, students were asked, “*Is there anything you would change about the Feedback Map to make it more useful for your learning?*” and “*Would you want Feedback Maps to be used in other assessments? Why or why not?*”

Interviews were conducted online via Zoom and recorded with participants’ consent. Transcripts were generated automatically by the platform, then checked against the recordings, corrected, and de-identified before analysis. The research team includes the subject instructors (LC and SB), who designed the Feedback Map and authored the Master Logic Path, and therefore has an interest in the intervention’s success. To limit this influence, interviews were conducted by WC, AC, and SP, researchers not involved in teaching or marking the subject, so that students could speak candidly without concern for their standing in the subject. The same researchers analysed the transcripts using reflexive thematic analysis (Braun & Clarke, 2022). After familiarisation through repeated reading, each transcript was coded line by line in a spreadsheet. Coding was primarily inductive, staying close to students’ own words. The four areas of the interview protocol and the study’s framing in Cognitive Load Theory and SRL served as sensitising concepts rather than a fixed coding frame. Codes sharing a central idea were clustered into candidate themes, which were reviewed against the coded extracts and the full dataset, then defined and named. Candidate themes were discussed between researchers and refined through discussion. Rigour was supported by an audit trail of codes, theme revisions and analytic memos, and by retaining divergent opinions, such as students who preferred written feedback for minor errors, rather than absorbing them into majority themes.

# Results

A thematic analysis of the semi-structured interviews ($n=6$) yielded five key themes regarding students’ cognitive and pedagogical interactions with the *Mathematical AI-Feedback Maps*.

## Theme 1: Effective Error Localisation via Visual Cues

Students overwhelmingly agreed that the spatial and visual design made identifying their logical mistakes intuitive and straightforward. The colour-coded system, particularly the use of red diagnostic boxes, was universally praised for drawing immediate attention to logical errors. As Student 5 observed, the red visual indicators accurately aligned with the specific mistakes their tutor had previously flagged. Beyond colour, the sequential layout provided a clear blueprint of the expected logical process, with Student 1 highlighting that the map served as a structural guide for resolving the problems correctly. Furthermore, warning icons successfully signalled areas requiring special attention. Student 6 pointed out that the visual markers effectively directed their attention to specific areas needing review. Locating the error on the map also shaped how students explained their lost marks. Student 5 attributed the deduction to a specific step in their own reasoning rather than to the marking.

## Theme 2: Explicating Expert Logic and Mathematical Reasoning

A major advantage identified by the students was the map’s ability to make the implicitly held expert reasoning behind the model solution explicitly visible. Traditional model solutions often present the final mathematical steps without articulating the underlying rationale; however, the visual maps successfully externalise this process. Student 4 observed that the map illustrates the entire progression from the initial setup to the end result, clarifying the instructor’s intended process and the overall goal of the problem. Student 6 similarly described the map as acting as a visual overview that traces the workflow of the solution. By breaking the mathematics down into logical stages, the maps shifted the focus from simple calculation to deeper comprehension. As Student 3 highlighted, the visual format emphasises the underlying reasoning and explanatory steps. Because this expert logic was made transparent, students felt better equipped to internalise the methodology for future application. Student 2 summarised this benefit by noting that the clear logic presented in the image allows them to synthesise the information, formulate improved answers, and learn strategies for tackling similar problems in the future.

### Theme 3: The Map as a Pedagogical Complement

The feedback maps were predominantly viewed as a supplementary learning tool rather than a wholesale replacement for traditional marking and model solutions. Participants indicated the map effectively clarified the reasoning behind the model solution, with Student 1 explaining that reviewing the visual feedback helped them better comprehend the provided model answers. However, students maintained a strong preference for retaining the traditional model solution to access concrete mathematical formulas and stepwise calculations. Student 3 emphasised this, stating a personal preference for step-by-step solutions because they more directly demonstrate the mathematical processes. For minor errors or quick reviews, the traditional written feedback was occasionally preferred for its brevity, as noted by Student 5, who found that reviewing the teacher’s direct annotations was more efficient when simply scanning to see where marks were deducted.

### Theme 4: Information Overload and Schema Misalignment

Despite the benefits of visual localisation, the maps occasionally introduced extraneous cognitive friction through both formatting choices and conceptual misalignment. Students frequently perceived the diagnostic text as overly lengthy. Student 5, for instance, noted that the cautionary sections contained too much text. Furthermore, certain visual elements, such as large decision diamonds, occupied disproportionate screen space without adding sufficient pedagogical value. As Student 2 pointed out, the blue diamond shapes prompted questions but consumed excessive space, thereby reducing the overall information density of the map. Beyond formatting, a conceptual gap emerged regarding the alignment between the pre-defined expert logic and the students’ internal schemas. Student 2 articulated this challenge, explaining that the provided diagram might not match their own reasoning, requiring them to re-evaluate the expert’s problem-solving method. To bridge this cognitive gap and reduce information overload, students explicitly requested that their actual written submissions be integrated directly into the visual map to contextualise the errors. Student 3 suggested that incorporating their personal work alongside the correct answers within the map would allow them to immediately see their specific mistakes. Ultimately, students desire explicit side-by-side comparisons that guide them from their specific flawed logic to the map. Student 1 requested that the map integrate their personal thought process with the correct solutions, while Student 5 recommended including brief examples that directly contrast the expected answer with the student’s incorrect attempt.

### Theme 5: High Demand for Future Implementation

Students expressed a strong, unanimous desire for the Mathematical AI-Feedback Maps to be integrated into future assessments and across other subjects. Participants viewed the maps as a valuable platform for receiving detailed, accessible feedback, which they noted is especially beneficial when time constraints prevent them from seeking direct consultation with instructors. The maps were recognized as providing a more thorough and comprehensive review of their progress compared to receiving a standalone model solution. Furthermore, students appreciated having multiple forms of feedback, noting that receiving the visual maps alongside traditional methods allows them to cross-check their reasoning and better understand how to meet academic expectations in future tasks. Even among students who suggested specific formatting changes to improve readability, the overarching consensus remained that the visual feedback maps actively help improve their overall understanding of the course materials.

# Discussion

In engineering mathematics assessment, the learning goal is for students to reconstruct the logic of the model solution. Because a student’s written answer reflects their current schema (Sweller, 1988), the learning gap is the distance between that answer and the model solution. Viewed through the lens of Vygotsky’s (1978) Zone of Proximal Development (ZPD), effective instruction must meet the learner exactly where they are. Formative feedback must therefore act as a targeted scaffold within this ZPD, explicitly guiding students from their specific starting point to the desired end point without demanding an unassisted cognitive leap (Nicol & Macfarlane-Dick, 2006). To successfully traverse this zone, students face a sequential three-part cognitive challenge. First, they must understand exactly why their written answer is incorrect. Second, they must understand why the expert model solution is correct. Finally, they must understand how to correct their own internal understanding so they can see a clear, actionable, and scaffolded path from their flawed written answer to the correct model solution.

The interview findings suggest that the Mathematical AI-Feedback Map supports the first two objectives. When narrating their review of the map, students located their errors and articulated why the model solution was correct, describing the expert logic as more accessible once broken into discrete, sequential nodes. These steps provide evidence of students’ metacognitive reflection on their own reasoning, although, as self-reports, they capture perceived rather than directly measured changes in understanding. However, the map currently falls short of the third objective. Because the map primarily depicts the pre-defined logic of the expert model solution, it lacks the anchored scaffolding necessary to bridge the student’s unique internal schema within their individual ZPD. It illustrates the destination but does not map the exact guided road from where the student is currently standing, often forcing them to independently reconcile two conflicting lines of reasoning. Addressing this cognitive friction requires a tripartite approach to future feedback design that operates effectively within the student’s ZPD. An optimal diagnostic system must seamlessly integrate three distinct components. It must include the student’s original written answer to serve as the independent starting point, alongside the target model solution to serve as the destination. Crucially, it must also feature an integrated visual map that highlights specific mistakes directly on the student’s written answer, illuminates the correct logic of the model solution, and scaffolds the learning process by showing exactly how their distinct answer can be incrementally corrected to become the model solution.

The current iteration of the feedback map represents a significant step forward in making student mistakes and expert diagnostic reasoning visible. However, further enhancement is required to directly link the two together, maximising learning within the ZPD by providing students with visible, step-by-step guideposts on the pedagogical path from their initial attempt to mastery.

# Conclusion

This study extends the understanding of formative assessment in engineering mathematics by bridging generative AI with established cognitive and self-regulatory frameworks. By operationalising Vygotsky’s Zone of Proximal Development and Cognitive Load Theory within a visual feedback paradigm, the research demonstrates how externalising expert reasoning into spatial logic-traces can clarify pedagogical goals. Furthermore, the findings highlight the potential of these visual divergence points to foster internal causal attribution during the self-reflection phase of self-regulated learning.

Practically, the Mathematical AI-Feedback Map provides a scalable, Human-in-the-Loop architecture designed to supplement, rather than replace, traditional text-based grading. The automated pipeline, integrating OCR-to-LaTeX translation, AI-driven node alignment, and visual diagram generation, successfully localises logical errors and renders expert mathematical reasoning explicitly visible without sacrificing instructor pedagogical authority. Students overwhelmingly affirmed that these visual cues, particularly the targeted red diagnostic nodes, made identifying multi-step logical mistakes highly intuitive.

Despite these insights, the study has notable limitations. The qualitative methodology relies on a small sample size of six semi-structured interviews, meaning the findings are indicative rather than definitive. Additionally, the intervention revealed distinct challenges regarding information overload and schema misalignment. Because the current feedback maps visually present the pre-defined expert logic, they do not consistently align with a student’s unique internal schema, occasionally introducing cognitive friction through lengthy text blocks or excessive formatting elements. Future research must address this representational gap by shifting from a destination-focused map to a deeply anchored scaffolding model. Subsequent iterations of the feedback map will explore a tripartite design that directly integrates the student’s flawed written attempt alongside the expert model solution, dynamically mapping the precise corrective steps between the two. By providing visible, step-by-step guideposts that directly link a student’s unique starting point to mastery, future systems can fully bridge the cognitive distance and maximise learning within the individual’s ZPD.

## References

Ainsworth, S. (2006). DeFT: A conceptual framework for considering learning with multiple representations. *Learning and Instruction*, *16*(3), 183–198. https://doi.org/10.1016/j.learninstruc.2006.03.001

Aleven, V., McLaren, B. M., Sewall, J., & Koedinger, K. R. (2009). A new paradigm for intelligent tutoring systems: Example-tracing tutors. *International Journal of Artificial Intelligence in Education, 19*(2), 105–154.

Braun, V., & Clarke, V. (2022). *Thematic analysis: A practical guide*. Sage Publications.

Chen, L., Chow, W. W. Y., Peng, S., Fan, B., & Bandara, S. (2025). Bridging qualitative rubrics and AI: A binary question framework for criterion-referenced grading in engineering. In *36th Australasian Association for Engineering Education Annual Conference (AAEE2025)* (pp. 1125-1134). Brisbane, QLD: Engineers Australia.

Cohn, C., S, A. T., Mohammed, N., & Biswas, G. (2026). *CoTAL: Human-in-the-loop prompt engineering for generalizable formative assessment scoring and feedback* (arXiv:2504.02323). arXiv. https://doi.org/10.48550/arXiv.2504.02323

Creswell, J. W., & Creswell, J. D. (2023). *Research design: Qualitative, quantitative, and mixed methods approaches*. Sage Publications.

Hattie, J., & Timperley, H. (2007). The power of feedback. *Review of Educational Research*, *77*(1), 81–112. https://doi.org/10.3102/003465430298487

Leppink, J., Paas, F., Van der Vleuten, C. P. M., Van Gog, T., & Van Merriënboer, J. J. G. (2013). Development of an instrument for measuring different types of cognitive load. *Behavior Research Methods*, *45*(4), 1058–1072. https://doi.org/10.3758/s13428-013-0334-1

Nicol, D. J., & Macfarlane-Dick, D. (2006). Formative assessment and self-regulated learning: A model and seven principles of good feedback practice. *Studies in Higher Education*, *31*(2), 199–218. https://doi.org/10.1080/03075070600572090

Pecuchova, J., Benko, L., & Drlik, M. (2026). Reimagining feedback through generative AI in engineering education. *Computers and Education: Artificial Intelligence, 10*, 100574. https://doi.org/10.1016/j.caeai.2026.100574

Pintrich, P. R. (1991). *A manual for the use of the Motivated Strategies for Learning Questionnaire* (MSLQ) (ED338122). ERIC. https://eric.ed.gov/?id=ED338122

Reddig, J. M., Arora, A., & MacLellan, C. J. (2025). Generating in-context, personalized feedback for intelligent tutors with large language models. *International Journal of Artificial Intelligence in Education, 35*(6), 3459–3500. https://doi.org/10.1007/s40593-025-00505-6

Söderström, S., & Palm, T. (2024). Feedback in mathematics education research: A systematic literature review. *Research in Mathematics Education, 28*(1), 163–184. https://doi.org/10.1080/14794802.2024.2401488

Sweller, J. (1988). Cognitive load during problem solving: Effects on learning. *Cognitive Science, 12*(2), 257–285. https://doi.org/10.1207/s15516709cog1202_4

Vygotsky, L. S. (1978). *Mind in society: Development of higher psychological processes*. Harvard University Press. https://doi.org/10.2307/j.ctvjf9vz4

Weiner, B. (1985). An attributional theory of achievement motivation and emotion. *Psychological Review*, 92(4), 548–573.

Weiner, B. (2010). The development of an attribution-based theory of motivation: A history of ideas. *Educational Psychologist, 45*(1), 28–36. https://doi.org/10.1080/00461520903433596

Zimmerman, B. J. (2002). Becoming a self-regulated learner: An overview. *Theory Into Practice*, 41(2), 64–70. https://doi.org/10.1207/s15430421tip4102_2

Zimmerman, B. J., & Moylan, A. R. (2009). Self-regulation: Where metacognition and motivation intersect. In D. J. Hacker, J. Dunlosky, & A. C. Graesser (Eds.), *Handbook of Metacognition in Education* (1st ed., pp. 299-315). Routledge.

## Ethics statement

This study was approved under the Faculty’s Teaching and Learning Laboratory Teaching Evaluation Protocol of the University of Melbourne (Approval No. 29248).

## Copyright statement